\newcommand{\ph}{--}                     % 
\documentclass[journal]{IEEEtran}
\usepackage{multirow}
\usepackage[utf8]{inputenc}
\usepackage{amsmath, amssymb, amsthm}
\usepackage{graphicx}
\usepackage{dblfloatfix}
\usepackage{hyperref}
\usepackage{cleveref}
\usepackage{tikz}
\usepackage{dsfont}
\usetikzlibrary{shapes.geometric, arrows.meta, positioning, fit, backgrounds, calc}
\usepackage{booktabs}
\usepackage{algorithm}
\usepackage{algpseudocode}
\usepackage{enumitem}
\usepackage{graphicx}
\usepackage{subcaption}
\usepackage{float}
\usepackage{comment}
\usepackage{hyperref}
\usepackage{orcidlink}

\newcommand{\PP}{\mathbb{P}}
\begin{document}

\title{Sensing Downstream Uncertainty via Spectral-Adaptive Conformal Prediction}

\author{Luis Marchante Arjona\,\orcidlink{0009-0003-0388-4366},
        Protim Bhattacharjee\,\orcidlink{0000-0002-2490-0658}
        and Peter Jung\,\orcidlink{0000-0001-7679-9697}

\thanks{L. Marchante Arjona, P. Bhattacharjee and P. Jung are with the German Aerospace Center (DLR), Institute of Space Research, Berlin, Germany (e-mail: luis.marchantearjona@dlr.de; Protim.Bhattacharjee@dlr.de; peter.jung@dlr.de).}
}

\maketitle

% =============================================================================
\begin{abstract}
Machine learning models deployed onboard Earth observation platforms
increasingly perform critical tasks autonomously, yet incoming sensor data
can be degraded by calibration drift, detector artifacts and sensor noise.
Such disturbances induce a distribution shift between training-calibration and
inference data without changing scene semantics, i.e., \emph{covariate shift}, hence compromising the reliability of the model's predictions, gauged by its uncertainty quantification. To study the reliability of such integrated sensor-AI systems, we turn to conformal prediction (CP), method that returns a set of labels rather than a point prediction, carrying a finite-sample, distribution-free \emph{coverage guarantee}: the true label is contained in a prediction set with probability at least \(1-\alpha\), provided calibration and inference data are exchangeable. However, distribution shift breaks exactly this condition. Hence, this work proposes a label-free framework that restores that guarantee. A first-order perturbation analysis identifies two quantities governing how far a model's prediction can move, the magnitude of the corruption, measured by the reconstruction error of a frozen autoencoder and the local sensitivity of the model, measured by its input--output Jacobian. Their product defines an ordinal score that partitions the input space into groups calibrated separately, a conformal Mondrian construction, so that the distribution shift is absorbed among groups, rather than corrected using density ratio estimation. This framework requires no labels, no access to the test inputs, no retraining of the task model and reduces to a partition of the calibration scores with one threshold per group. Across five remote sensing datasets spanning hyperspectral, multispectral and aerial imagery, three remote sensing tasks, four CNN and Foundation models and four corruption types, the proposed methods attain the $1-\alpha$ level in up to 89\,\% of evaluated configurations, against 21\,\% for split conformal prediction (SCP) and to 41\,\% for weighted conformal prediction (WCP), the standard baseline under covariate shift. The proposed Mondrian methods are optimal solutions in the trade-off between undercoverage and set size in eight out of ten dataset and corruption severities, with their coverage most stable across methods. We also provide operating limit metrics available at deployment. The result is a lightweight safety layer for uncertainty-aware onboard remote sensing, requiring no retraining of the task model.
\end{abstract}


%%%%%%%%%%%%%%%%%%%%%%%%%%%%%%%%%%%%%%%%%%%%%%%%%
\section{Introduction}

Spaceborne imaging spectrometers operate under a data volume that the downlink
cannot accommodate in full. Instruments such as DESIS~\cite{krutz2019desis} and
missions such as EnMAP~\cite{storch2023enmap} acquire hundreds of contiguous spectral bands at
high spatial sampling and the resulting products are selected, compressed or
discarded according to criteria evaluated in orbit. The $\Phi$-Sat-1 mission demonstrated that this selection can be delegated to an onboard deep learning network~\cite{giuffrida2022phisat} and $\Phi$-Sat-2 now operates a set of such applications in orbit~\cite{marin2025phisat2}. 

These instrument's response drifts between onboard calibration events,
individual elements fail or saturate and push-broom spectrometers exhibit
spectral smile and keystone effects that vary across the swath~\cite{eismann2012hyperspectral},
so the radiometric and spectral characteristics of the sensor change over the
mission lifetime~\cite{krutz2019desis,storch2023enmap}. A model trained before
launch then receives inputs that no longer resemble its original training data and
correcting this, would ordinarily be out of reach once in orbit. 
Labels are produced on the
ground, by field campaigns and by visual interpretation of the imagery.
Retraining is bounded by the compute and power budgets of the platform.  
Degraded acquisitions appear only at deployment, with simulated corruptions to estimate
the extent that these are expected.

Therefore, at mission time, the assessment of the capabilities of such models can be quantified by its predictive downstream uncertainty. This uncertainty must be
established from the incoming data itself, making sensor and AI model one system in which the state of the instrument is an input to the processing chain, rather than a fixed assumption~\cite{boerner2022sensorai}.

Hence, these onboard pipelines are
being trained once on ground data and then deployed under conditions that inevitably
diverge from calibration:
sensor aging, uncorrected band striping, dead pixels, calibration drift and scene changes
all alter the marginal distribution of incoming spectra without necessarily changing the
relationship between spectral signatures and semantic classes: writing $X$ for
an input patch, $Y$ for its label and $P_{\mathrm{cal}}$ and $P_{\mathrm{test}}$ for the marginal
distributions of the calibration and inference data. When
$P_{\mathrm{test}}(X)\neq P_{\mathrm{cal}}(X)$ while the conditional
$P(Y\mid X)$ is unchanged, is known as \emph{covariate shift}~\cite{quinonero2009dataset}, a phenomenon that silently degrades model's reliability while producing no observable alarm.

Conformal prediction (CP)~\cite{gammerman1998learning,vovk2008tutorial,vovk2005algorithmic,angelopoulos2021gentle} offers a principled solution to quantify this uncertainty. In its simplest form, Split CP~\cite{papadopoulos2002inductive,lei2018distribution}, given any trained classifier $f$ and a held-out calibration set,
constructs a \emph{prediction set} $\mathcal{C}(X)$ for an
input $X_{n+1}$, a subset of
candidate classes that is guaranteed to contain the ground truth $Y_{n+1}$ with probability at least $1-\alpha$, \emph{regardless} of the classifier's internal architecture:
\begin{equation}
    \PP\bigl(Y_{n+1} \in \mathcal{C}(X_{n+1})\bigr) \geq 1 - \alpha
    \label{eq:cp}
\end{equation}

Under covariate shift, exchangeability between calibration and test data fails and the
\emph{coverage guarantee}~\eqref{eq:cp} no longer holds~\cite{vovk2005algorithmic}. The standard correction method for this is
\emph{Weighted Conformal Prediction} (WCP)~\cite{tibshirani2019conformal}, which
re-weights calibration samples by the density ratio
$w(X) = dP_{\mathrm{test}}(X)/dP_{\mathrm{cal}}(X)$, in a point-wise manner, to restore exchangeability.
WCP is theoretically appealing, but faces two fundamental, practical obstacles in the onboard hyperspectral setting: \emph{absolute continuity}
$P_{\mathrm{test}}\ll P_{\mathrm{cal}}$, so that the density ratio $w(X)$ is
well-defined everywhere and \emph{weighted exchangeability}, so that the
reweighted calibration scores behave as if drawn from the test distribution.

First, and more critically, WCP requires $P_{\mathrm{test}}\ll
P_{\mathrm{cal}}$: every region of the feature space to which the test distribution assigns positive probability mass must also have been observed during calibration. 
Consider a degradation severe enough to move test samples into a region of
the feature space where no calibration sample lies. The density ratio is then
undefined, making $w(X)\to\infty$. This is an
\emph{out-of-support} regime: no reweighting can correct for data the
calibration set never contained and in practice the estimator concentrates
its weight on a few samples, collapsing the effective sample size
exactly when reliable uncertainty quantification is most needed.

Second, estimating $w(X)$ from finite calibration data is statistically
ill-posed: the density ratio becomes unstable whenever the test distribution
places mass in regions of low calibration density. In high-dimensional spaces this is the norm rather than the exception and
estimating the ratio reliably becomes prohibitive~\cite{joshi2025conformal}. In
the hyperspectral setting moderate degradation pushes test pixels into
low-density calibration regions with variable weights that
destabilize the $1-\alpha$ threshold.

A third difference is operational: WCP is \emph{transductive}, requiring a batch of test data before it can be applied, whereas the proposed Mondrian construction is \emph{inductive}, depending only on the calibration set or weak assumptions on test data.

We address this gap with a \emph{model-agnostic, training-free} framework that
replaces point-wise density-ratio correction with a partition of the input data space. A first-order perturbation analysis, in
Sec.~\ref{subsec:score}, shows that two quantities govern how far a prediction
can move under corruption and the partition is built from these: an
autoencoder reconstruction error $e(X)$, which flags samples that deviate from clean-data structure and the Frobenius norm of the
input-output Jacobian $\|J(X)\|$, the local response of the model to a
perturbation. A threshold per group then yields a group-conditional
guarantee.

\begin{figure*}[t]
    \centering
    \includegraphics[width=\textwidth]{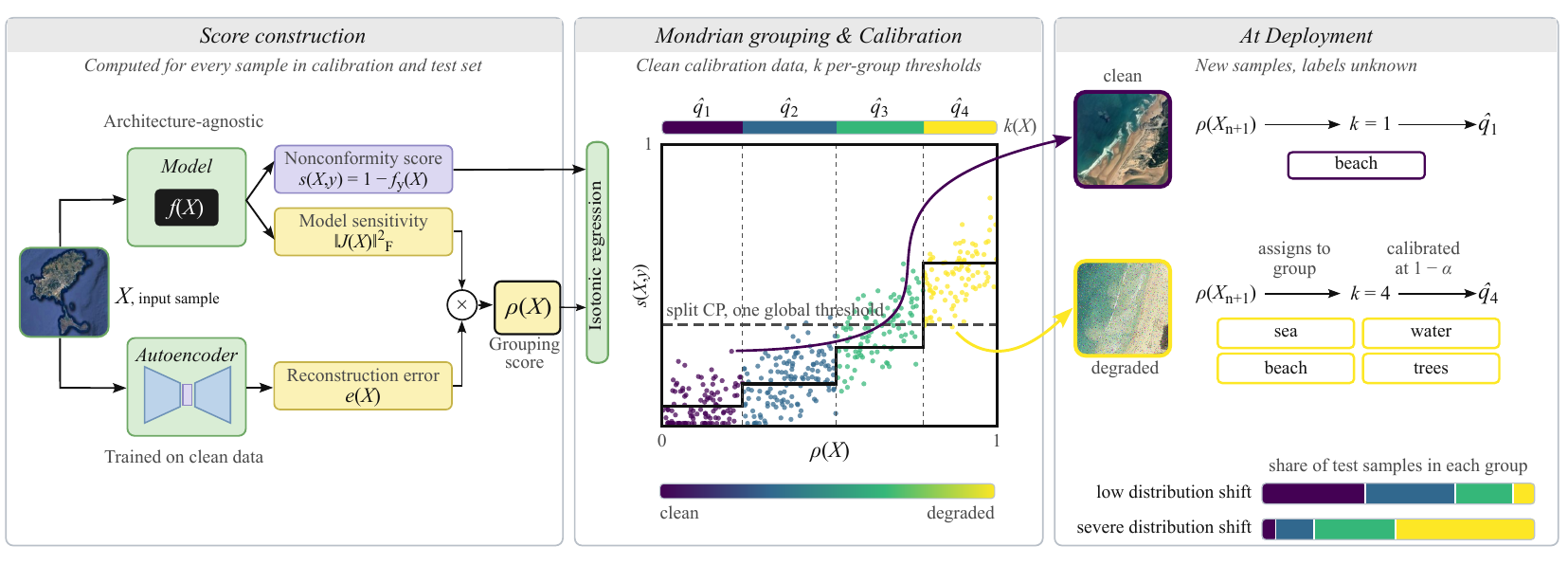}
    \tikz\node[rounded corners=3pt, fill=black!5, inner sep=5pt]{%
  \textit{Conformal guarantee}\quad
  $\mathbb{P}\bigl(Y_{n+1}\in\mathcal{C}(X_{n+1})\mid k(X_{n+1})=k\bigr)\ge 1-\alpha,
   \quad \forall\, k\in\{1,\dots,K\}\ \text{groups}$};
    \caption{Overview of the proposed Mondrian-$\rho$ framework. \textbf{Left.} The frozen model
returns the nonconformity score $s(X,y) = 1 - f_y(X)$~\eqref{eq:score} and the squared Jacobian norm $\lVert J(X)\rVert_F^2$~\eqref{eq:frobenius_bound} and an autoencoder trained on clean data returns the reconstruction error $e(X)$~\eqref{eq:ae_error}. Their product is the label-free grouping score $\rho(X)$~\eqref{eq:rho}. \textbf{Center.} Using clean calibration data, an isotonic fit~\eqref{eq:isotonic} of $s$ on $\rho$ defines the groups $k(X)$ with one threshold $\hat{q}_k$~\eqref{eq:q_k} per group, against the single global threshold of split conformal prediction (dashed). \textbf{Right.} A new acquisition patch $X_{n+1}$ is assigned to the group containing $\rho(X_{n+1})$ and takes that group's threshold. Under distribution shift, the same scene may move to a higher group receiving a wider prediction set (more labels) with bars showing the share of test samples per group. The conformal guarantee of this construction is at~\eqref{eq:mondrian_guarantee}.
    }
    \label{fig:framework}
\end{figure*}

This is an instance of Mondrian CP ~\cite{vovk2003mondrian}, which offers \emph{group-conditional coverage},
\begin{equation}
    \PP\bigl(Y_{n+1} \in \mathcal{C}(X_{n+1}) \mid k(X_{n+1}) = k\bigr) \geq 1 - \alpha
    \label{eq:mondrian_intro}
\end{equation}
provided that calibration and test scores are exchangeable within each group $k$.

% =============================================================================
% CONTRIBUTIONS 
% =============================================================================
\smallskip\noindent{Our main contributions are be summarized as:}
\begin{enumerate}[leftmargin=*]

    \item \textbf{A label-free, task-aware grouping score tailored to remote sensing.}
    The score $\rho(X)=e(X)\cdot\lVert J(X)\rVert_F^{2} $ combines the reconstruction error of a frozen autoencoder, capturing deviations from clean-data structure, with the input--output Jacobian norm of the downstream model, capturing predictive sensitivity. The resulting method is architecture-agnostic, label-free at deployment and applicable across remote sensing modalities and prediction tasks.

    \item \textbf{A conformal Mondrian construction that absorbs the distribution shift among groups.} Group-specific calibration provides conditional coverage at level $1-\alpha$ under within-group exchangeability by~\eqref{eq:mondrian_intro}, without density-ratio estimation or access to test inputs. Unlike weighted conformal prediction, it remains applicable when $P_{\mathrm{test}}\not\ll P_{\mathrm{cal}}$.

    \item \textbf{Robustness to unknown corruption types.}
    Proxy calibration using synthetic corruptions representative of degradations encountered in optical remote sensing instruments, restores the guarantee regardless of whether the corruption type matches the test-time degradation, within one standard deviation across SNR severity levels (Table~\ref{tab:proxy_ablation}). The partition responding to
    the magnitude of the perturbation, rather than to its form, relaxes the need for samples from the actual shifted distribution required by weighted baselines.

    \item \textbf{Extensive evaluation and identification of operating limits.} Experiments spanning hyperspectral, multispectral and
    aerial imagery, show that the Mondrian proxy variants attain the nominal level in up to 89\,\% of evaluated configurations, compared with at most 41\,\% for weighted baselines. They achieve the best undercoverage--set size trade-off in eight of ten dataset--SNR pairs (Fig.~\ref{fig:pareto}). We further identify three operating limits and provide label-free diagnostics to detect them, characterizing when the proposed construction ceases to be reliable (Sec.~\ref{sec:limits}).

\end{enumerate}

\noindent To the best of our knowledge, no prior work couples unsupervised characterization of the input distribution with the sensitivity of the downstream model to construct a conformal Mondrian partition for uncertainty quantification, nor delimits the regimes in which such a construction ceases to apply.

\section{Related Work}
\label{sec:related_work}

\subsection{Uncertainty Quantification for Remote Sensing}
Several approaches supply uncertainty estimates without formal coverage guarantees. Monte Carlo dropout~\cite{gal2016dropout} approximates predictive uncertainty through stochastic forward passes, deep ensembles~\cite{lakshminarayanan2017simple} aggregate independently trained models, and post-hoc calibration such as temperature scaling~\cite{guo2017calibration} rescales confidence scores after training. 
None provides distribution-free finite-sample guarantees and each requires either architectural modification, several models or assumptions about the output distribution. Uncertainty under domain shift between acquisition conditions has been examined in the hyperspectral literature~\cite{audebert2019deep,paoletti2019deep}, again without formal guarantees. The framework described here requires no architectural change and yields valid uncertainty quantification irrespective of the internal calibration of the classifier.

\subsection{Conformal Prediction and Covariate Shift}
Conformal prediction~\cite{vovk2005algorithmic} supplies distribution-free, finite-sample coverage guarantees for any pre-trained model. Split conformal prediction~\cite{papadopoulos2002inductive,lei2018distribution} is the variant adopted in practice: a held-out calibration set yields a nonconformity quantile that controls marginal coverage under exchangeability alone. Its simplicity has driven adoption across computer vision~\cite{angelopoulos2021uncertainty}, natural language processing~\cite{quach2024conformal} and medical imaging~\cite{lu2022fair}, whilst applications to remote sensing remain comparatively scarcee, with onboard deployment under domain shift examined only recently~\cite{marchante2025onboard}.

Exchangeability fails under covariate shift. Barber \emph{et al.}~\cite{barber2023conformal} quantify the coverage lost and show that this loss shrinks when calibration is concentrated on data resembling the test point. Weighted conformal prediction (WCP)~\cite{tibshirani2019conformal} addresses this by reweighting calibration
samples with the likelihood ratio $w(X)=p_{\mathrm{test}}(X)/p_{\mathrm{cal}}(X)$, restoring a weighted form of exchangeability provided that $P_{\mathrm{test}}\ll P_{\mathrm{cal}}$. Practical estimation of $w$ relies on widely used direct density-ratio methods such as KLIEP~\cite{sugiyama2008direct} (Kullback–Leibler Importance Estimation Procedure), which directly estimates the density ratio through the minimization of the Kullback–Leibler divergence between $P_{\mathrm{test}}$ and $P_{\mathrm{cal}}$. Extensions include covariate-shift-robust intervals for regression~\cite{lei2021conformal} and domain-adaptive classifiers~\cite{podkopaev2021distribution}. All reweighting approaches share a structural failure mode: where the test distribution places mass outside the calibration support, the ratio is undefined and no finite reweighting restores coverage. In fact, determining that support is itself a hard problem in high dimension~\cite{scholkopf2001estimating}. A second difficulty is statistical: estimating a density ratio in high dimension from a finite calibration set yields weights whose effective sample size may be a small fraction of the nominal one.

A second family of methods avoids the likelihood ratio altogether, the quantity that weighted conformal prediction requires and that is hard to estimate in high dimension, the norm in hyperspectral data. Cauchois \emph{et al.}~\cite{cauchois2024robust} replace it by the worst case over an $f$ divergence ball of radius $r$ around the source distribution, a distributionally robust construction in the spirit of adversarial worst-case
analysis. This radius itself is fixed in advance and is not interpretable from the data, choosing a divergence radius is an ongoing problem and protecting against all shifts yields conservative (larger) prediction sets, even when the shift that occurs are mild. Joshi \emph{et al.}~\cite{joshi2025conformal} instead regularise a quantile regression so that the threshold function is obtained without the ratio, attaining the target coverage up to a controllable error term. That method still requires samples from the shifted distribution, the same requirement as weighted conformal prediction refitted on the test inputs.

Correia and Louizos~\cite{correia2025nonexchangeable} also avoid density ratios, estimating the loss of coverage under an arbitrary shift by optimal transport between calibration and test samples. As with weighted conformal prediction, the correction is constructed once samples from the shifted distribution are available, whereas the grouping proposed here, aside from being more methodologically tractable, is calibrated without any such samples and assigns each sample to a group on its own.

In contrast, Mondrian conformal prediction~\cite{vovk2005algorithmic,vovk2003mondrian} partitions the sample space and calibrates a separate threshold within each grouping, yielding coverage conditioned on group membership rather than marginally. Class-conditional conformal prediction~\cite{vovk2003mondrian} is the special case in which groups correspond to true labels. More recent work explores partitions learned from the calibration set~\cite{guan2023localized,izbicki2022cd} or derived from model uncertainty~\cite{angelopoulos2021uncertainty}. Cauchois \emph{et al.}~\cite{cauchois2021knowing} observe that marginal guarantees distribute coverage unevenly, attending to easy examples at the expense of difficult ones and address multiclass and multi-label prediction through quantile regression and tree-structured label sets. 

Closest in spirit to the present work, Guan~\cite{guan2023localized} localizes the calibration by weighting each calibration score with a kernel centered on the test point, which introduces a dissimilarity on the feature space and a bandwidth and recomputes the weights for every test sample. The grouping function proposed here realizes a similar principle through a physically interpretable statistic, without density estimation of any kind.

The autoencoder used here is an established unsupervised detector of spectral deviation~\cite{xiang2022hyperspectral}, in the tradition of detectors such as Reed--Xiaoli~\cite{reed1990adaptive}. While detection is not the objective of the present work, those detectors answer whether a sample is unusual, whereas the question here is whether the prediction made from it remains trustworthy and a deviation to which the classifier is insensitive has no bearing on that question. The reconstruction error therefore enters only as one of the two terms of the grouping score and is not evaluated as a detector.

% =============================================================================
\section{Methodology}
\label{sec:methodology}

\subsection{Setup and Notation}
\label{subsec:setup}
A sample is a patch $X\in\mathbb{R}^{P\times P\times B}$ with $P$ the side of the window in pixels and $B$ the number of bands, either a window centered on a labeled pixel or an entire scene.

Two components remain frozen throughout deployment:

\begin{itemize}[leftmargin=*]
    \item A classifier $f$ whose outputs are per-class scores in $[0,1]$. For single-label tasks with $C$ classes these are softmax outputs summing to one; for multi-label tasks with $L$ labels they are $L$ independent sigmoid outputs. The nonconformity score, which measures how poorly a candidate label $y$ fits a sample, \begin{equation}
        s(X,y) = 1 - f_y(X),
        \label{eq:score}
    \end{equation}
    where $f_y(X)$ is the score the classifier assigns to $y$.
    \item An autoencoder trained on clean data alone. Two convolutions with
    batch normalization compress each sample into a latent of 32 channels,
    from which a mirrored decoder reconstructs it~\cite{hinton2006reducing}, so
    a sample unlike the training data is reconstructed poorly. Its reconstruction error is
    \begin{equation}
        e(X)=\tfrac{1}{d}\bigl\lVert \mathrm{AE}(X)-X\bigr\rVert^{2},
        \label{eq:ae_error}
    \end{equation}
    where $d$ is the dimension of $X$  and $\lVert\cdot\rVert$ is the $\ell_2$ norm. 
\end{itemize}

A calibration set $\mathcal{D}_{\mathrm{cal}}=\{(X_i,Y_i)\}_{i=1}^{n}$ of clean labeled
samples is available at deployment, while test samples $\mathcal{D}_{\mathrm{test}}$ may arrive corrupted.

% -----------------------------------------------------------------------------
\subsection{Task-aware Grouping Score}
\label{subsec:score}

Mondrian conformal prediction~\cite{vovk2003mondrian} partitions the sample space into groups, each with its own $1-\alpha$ threshold, thereby providing a group-conditional coverage guarantee under local
exchangeability, i.e., when the calibration and test nonconformity scores follow the same distribution within each group:
\begin{equation}
    {P}_{\mathrm{cal}}\bigl(s\le t \mid k(X)=k\bigr)
    \;=\;
    {P}_{\mathrm{test}}\bigl(s\le t \mid k(X)=k\bigr)
    \quad \forall\, t 
    \label{eq:local_exchange}
\end{equation}

where $s(X,Y)$ is the nonconformity score \eqref{eq:score}, $t$ ranges over its possible values and $k(X)$ denotes the group to which the partition assigns $X$.

The design problem is therefore to construct a partition, computable at deployment without labels and without knowledge of the corruption, under
which~\eqref{eq:local_exchange} holds. The present subsection
derives one. The construction is an instance of Mondrian conformal prediction
in which group membership is determined by a label-free score computed from the input rather than by a class label or a geospatial region.

\smallskip\noindent\textbf{Score displacement under perturbation.}
Covariate shift enters~\eqref{eq:local_exchange} through the displacement of the
nonconformity score induced by a given corruption. Writing the corrupted sample as
$\tilde X = X+\varepsilon$, define
\begin{equation}
    \Delta(X,Y)\;=\;s(\tilde X,Y)-s(X,Y)\;=\;f_Y(X)-f_Y(\tilde X)
    \label{eq:displacement}
\end{equation}

Samples whose scores are displaced by comparable amounts, when grouped
together, preserve the alignment of the conditional score distributions
required by~\eqref{eq:local_exchange}. Neither $Y$ nor $\varepsilon$ is
observable at test time, so $\Delta$ cannot be evaluated, so the partition must
instead rely on quantities computable from the corrupted sample alone.

\smallskip\noindent\textbf{First-order perturbation analysis.}
Assuming $f$, typically a soft classifier,  differentiable at $X$ and $\varepsilon$ sufficiently small that
second-order terms may be neglected,
\begin{equation}
\Delta(X,Y)= -\,\nabla_{\!X} f_Y(X)^{\!\top}\varepsilon
             + \mathcal{O}(\lVert\varepsilon\rVert^{2})
\end{equation}
where $\nabla_{\!X} f_Y(X)$ denotes the gradient of the output component
associated with class $Y$ with respect to the input. Applying the
Cauchy--Schwarz inequality, gives the bound
\begin{equation}
    \bigl|\Delta(X,Y)\bigr|
    \;\lesssim\;
    \bigl\lVert\nabla_{\!X} f_Y(X)\bigr\rVert\;\lVert\varepsilon\rVert 
    \label{eq:cauchy_schwarz}
\end{equation}
The displacement of the score is therefore governed by the interaction of two
quantities: the magnitude of the perturbation, and the local sensitivity of
the classifier at that sample. Either alone is uninformative: a perturbation
confined to a region in which the classifier is insensitive leaves the
prediction unchanged, and sensitivity in the absence of perturbation produces
no displacement. Hence a partition that is to be homogeneous in $\Delta$ must incorporate both. Sec.~\ref{subsec:score_ablation} tests this claim empirically by evaluating each factor in isolation.

\smallskip\noindent\textbf{Removing the label dependence.}
The gradient $\nabla_{\!X} f_Y$ requires the true class, $Y$, which is unavailable
at test time. Since the squared Frobenius norm of the Jacobian is the sum of
the squared per-class gradients,
\begin{equation}
    \max_{y}\bigl\lVert\nabla_{\!X} f_y(X)\bigr\rVert^{2}
    \;\le\;\lVert J(X)\rVert_{F}^{2},
    \label{eq:frobenius_bound}
\end{equation}
so that $\lVert J\rVert_F^{2}$ upper-bounds the sensitivity term
in~\eqref{eq:cauchy_schwarz} irrespectively of the true label. This bound is label-free. 

\smallskip\noindent\textbf{A label-free proxy for perturbation magnitude.}

The term $\lVert\varepsilon\rVert$ is also unobservable. The autoencoder,
trained only on clean data, reconstructs corrupted samples less accurately,
so its reconstruction error $e(\tilde X)$ indicates the magnitude of the
perturbation. No functional relation to $\lVert\varepsilon\rVert$ is claimed:
only that $e$ increases as a sample moves away from the structure of the clean
data, which suffices to rank samples.

\smallskip\noindent\textbf{The Mondrian grouping score.}
Combining the two label-free squared norms gives
\begin{equation}
    \rho(\tilde X)\;= e(\tilde X)\cdot\;\lVert J(\tilde X)\rVert_{F}^{2}
    \label{eq:rho}
\end{equation}
in which the first factor reflects the magnitude of the observed deviation
from the clean-data structure and the second, the local sensitivity of the
classifier to input perturbations. Following~\eqref{eq:cauchy_schwarz},
a sample is consider anomalous when both factors are large: it has been perturbed, and
the classifier responds to perturbation at that point. If either factor is
small, the prediction is unlikely to move.

Regarding the grouping score, $\rho$ is
\emph{not} presented as an estimator of $\Delta$, of $\mathbb{E}[\Delta^{2}]$,
or of any property of the corruption process. The first-order analysis
motivates \emph{which} two quantities are relevant and \emph{why} both are
required.
More importantly, $\rho$ is used solely as an
\emph{ordinal} statistic: only the (degradation increasing) ordering it induces over samples enters the
partition of Sec.~\ref{subsec:partition}. Its absolute scale is therefore
immaterial, the normalization applied in practice leaves the resulting groups
unaltered and an estimator of $\rho$ that preserves the ordering yields identical predictions. 
This has a direct consequence for the scope of the method. As the argument
assumes no particular noise model, applicability of $\rho$ is not
restricted to additive Gaussian perturbations. Whether ordering induced by $\rho$ is informative for a given corruption type is treated in
Sec.~\ref{sec:results}.

% =============================================================================

\begin{algorithm}[t]
\caption{Proposed task-aware CP Mondrian-$\rho$}
\label{alg:mondrian_cp}
\begin{algorithmic}[1]
\Require Frozen classifier $f$, frozen autoencoder, calibration set
         $\mathcal{D}_{\mathrm{cal}}=\{(X_i,Y_i)\}_{i=1}^{n}$, coverage target
         $1-\alpha$.
\Ensure  Prediction set $\mathcal{C}(X_{n+1})$ for a test sample.
\Statex \textbf{Calibration}
\For{$i=1,\dots,n$}
    \State $e(X_i)\leftarrow$ autoencoder reconstruction error
    \State $\lVert J(X_i)\rVert_F^{2}\leftarrow$ model sensitivity
    \State $s_i\leftarrow 1-f_{Y_i}(X_i)$

\Comment{nonconformity scores;
             \eqref{eq:multilabel_score} for multi-label}
\EndFor
\State $\rho_i\leftarrow\dfrac{e(X_i)}{\max_i e(X_i)}\cdot
        \dfrac{\lVert J(X_i)\rVert_F^{2}}{\max_i\lVert J(X_i)\rVert_F^{2}}$

\Comment{grouping score, \eqref{eq:rho}}
\State Random split $\mathcal{D}_{\mathrm{cal}}$ into two
       disjoint halves $\mathcal{D}^{A}_{\mathrm{cal}}$ and
       $\mathcal{D}^{B}_{\mathrm{cal}}$
       \Comment{stratified by clean and proxy for proxy variants}
\State Isotonic regression of $\{s_i\}$ on $\{\rho_i\}$ over
       $\mathcal{D}^{A}_{\mathrm{cal}}$; let $\hat s$ be the fitted step
       function
\State $\mathcal{A}\leftarrow$ the midpoints in $\rho$ between consecutive
       samples of $\mathcal{D}^{A}_{\mathrm{cal}}$ at which $\hat s$ increases
       \Comment{one cut per step}
\While{groups hold fewer than $\lceil 1/\alpha\rceil$ samples of
       $\mathcal{D}^{B}_{\mathrm{cal}}$}
    \State Remove from $\mathcal{A}$ the cut bounding the smallest group
\EndWhile
\State $K\leftarrow|\mathcal{A}|+1$;\; assign each
       $X_i\in\mathcal{D}^{B}_{\mathrm{cal}}$ to a group $k_i$ by comparing
       $\rho_i$ against the cuts in $\mathcal{A}$
\For{$k=1,\dots,K$}
    \State $\hat q_k\leftarrow$ the $\beta_k$-quantile of
           $\{s_i: X_i\in\mathcal{D}^{B}_{\mathrm{cal}},\; k_i=k\}$,
           with $\beta_k$ the $1-\alpha$ finite-sample level
           of~\eqref{eq:q_k}
\EndFor
\Statex \textbf{Inference}
\State Compute $\rho(X_{n+1})$, normalized by calibration maxima
\State $k\leftarrow$ group of $\rho(X_{n+1})$ under the cuts in $\mathcal{A}$
\State \Return $\mathcal{C}(X_{n+1})=\{y: 1-f_y(X_{n+1})\le\hat q_{k}\}$
\end{algorithmic}
\end{algorithm}

% -----------------------------------------------------------------------------
\subsection{Partition, Calibration and Prediction}
\label{subsec:partition}

\noindent\textbf{Partition.}
The grouping score induces a ranking over the samples, from those whose prediction a
perturbation leaves nearly unchanged to those whose prediction it alters most. What remains is to choose where to divide this ordering into groups. A cut placed where $\rho$ varies, but the expected nonconformity does not consumes resolution without improving homogeneity, whilst a group holding fewer than $\lceil 1/\alpha\rceil$ samples admits no $(1-\alpha)$ threshold. Both requisites are met by deriving the positions of the cuts from the calibration data. Index the calibration samples so that $\rho_1\le\cdots\le\rho_n$, and fit an isotonic regression~\cite{barlow1972statistical} of their nonconformity scores on $\rho$,
\begin{equation}
    \hat s=\arg\min_{u_1\le\cdots\le u_n}\sum_{i}(u_i-s_i)^2 ,
    \label{eq:isotonic}
\end{equation}
where the $u_i$ are the fitted values, constrained to be non-decreasing in
$\rho$. The solution is a step function whose blocks are
maximal runs of samples sharing a fitted value, so that $\hat s$ is a monotone
estimate of the expected nonconformity as a function of $\rho$. The groups are
those blocks: a cut is placed at every boundary at which $\hat s$ increases,
translated back to the $\rho$ axis as the midpoint between the two samples
delimiting the block. Blocks are then merged, by removing the cut adjacent to
the smallest group and whose adjacent fitted values are closest, until every
group holds at least $\lceil 1/\alpha\rceil$ samples. The Mondrian bound requires the grouping map to be fixed before those scores are seen, to preserve the permutation symmetry within each group so the finite-sample guarantee holds exactly. This is done by fitting \eqref{eq:isotonic} on one half of $\mathcal{D}_{\mathrm{cal}}$ and calibrating the thresholds on the other. Writing $k(X)\in\{1,\dots,K\}$ for the resulting group index, the number of groups $K$ being determined by the calibration data rather than fixed a priori.

\smallskip\noindent\textbf{Calibration and prediction.}
An $(1-\alpha)$ empirical quantile is calibrated per group,
\begin{equation}
    \hat q_k=\hat Q_{\beta_k}\bigl(\{s_i: k(X_i)=k\}\bigr),
    \qquad
    \beta_k=\frac{\lceil(1-\alpha)(n_k+1)\rceil}{n_k}
    \label{eq:q_k}
\end{equation}
with $n_k$ the number of calibration samples in group $k$.

Hence the prediction
set for a new test sample $X_{n+1}$ is
\begin{equation}
    \mathcal{C}(X_{n+1})=\bigl\{\,y\;:\;
    s(X_{n+1},y)\le \hat q_{k(X_{n+1})}\,\bigr\}
    \label{eq:pred_set}
\end{equation}

Following standard usage in conformal prediction, we refer to the average number
of $y$ labels per prediction set as \emph{efficiency}, a method being more efficient when it
reaches the same coverage with fewer labels.

Under~\eqref{eq:local_exchange} this yields the \emph{group-conditional coverage} guarantee of
Mondrian conformal prediction,
\begin{equation}
    \PP\bigl(Y_{n+1} \in \mathcal{C}(X_{n+1}) \mid k(X_{n+1}) = k\bigr) \geq 1 - \alpha
    \label{eq:mondrian_guarantee}
\end{equation}
in its marginal coverage form. The covariate shift is absorbed \emph{between}
groups by the partition rather than corrected \emph{within} groups by
reweighting, so no absolute-continuity condition on $P_{\mathrm{test}}$ with
respect to $P_{\mathrm{cal}}$ is required, nor density estimation. Algorithm~\ref{alg:mondrian_cp}
summarises the proposed method. The weighted conformal
baseline against which it is compared is given in the supplementary material, Algorithm~S2.

\begin{figure*}[t]
\centering
\includegraphics[trim=75pt 0 0 0, clip, width=\linewidth]{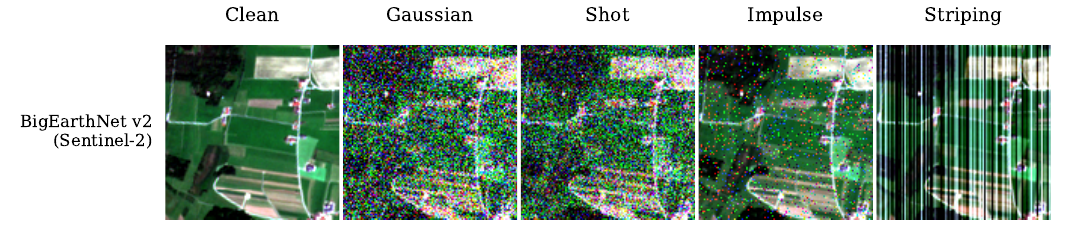}
\caption{A BigEarthNet v2 sample, clean and under the four corruptions at 10\,dB, shown as an RGB composite of bands B4, B3 and B2. Table~\ref{tab:perturbations}
defines the corruption models.}
\label{fig:snapshots}
\end{figure*}

% -----------------------------------------------------------------------------
\subsection{Computing the Jacobian Norm}
\label{subsec:jacobian}

The sensitivity factor of~\eqref{eq:rho} accounts for most of the computational cost of the method.  Automatic differentiation returns vector--Jacobian products rather than the Jacobian itself,  so each row requires its own backward pass and the exact norm
\begin{equation}
    \lVert J(X)\rVert_F^{2}=\sum_{c=1}^{C}\lVert\nabla_{\!X} f_c(X)\rVert^{2}
    \label{eq:exact_frobenius}
\end{equation}
costs $C$ backward passes over a single forward graph. The cost per sample is
therefore linear in the label cardinality and does not depend on the size of the calibration set.

\begin{table}[t]
\centering
\caption{Corruption models. All at same SNR noise power.}
\label{tab:perturbations}
\renewcommand{\arraystretch}{1.2}
\resizebox{\columnwidth}{!}{%
\begin{tabular}{lll}
\toprule
\textbf{Corruption} & \textbf{Formulation ($x_b$: band $b$ of the input)} & \textbf{Physical origin} \\
\midrule
Gaussian & $\tilde x_b = x_b + \mathcal{N}(0,\sigma^2)$ & readout and thermal noise \\
Shot     & $\tilde x_b \sim \mathrm{Poisson}(x_b s)/s$  & photon-counting statistics, gain $s$ \\
Impulse  & $\tilde x_b \in \{x_{\min},x_{\max}\}$ with probability $p$ & dead pixels, saturation \\
Striping & per-column offset, shared across bands & detector calibration drift \\
\bottomrule
\end{tabular}}
\end{table}

\smallskip\noindent\textbf{An unbiased estimator.}
Because~\eqref{eq:exact_frobenius} is a sum over classes, it admits a
straightforward sampling estimator. Drawing a subset
$S\subset\{1,\dots,C\}$ of size $m$ uniformly without replacement and
rescaling,
\begin{equation}
    \widehat{\lVert J(X)\rVert}_F^{2}
    =\frac{C}{m}\sum_{c\in S}\lVert\nabla_{\!X} f_c(X)\rVert^{2},
    \label{eq:subsampled_frobenius}
\end{equation}
each class enters with probability $m/C$, so that
$\mathbb{E}\bigl[\lVert\widehat{J} \rVert_F^{2}\bigr]=\lVert J\rVert_F^{2}$.
The estimator is unbiased by construction and requires no assumption about the
model or about the distribution of the per-class gradients. Costing $m$
backward passes rather than $C$, resulting in a nominal speed-up of $C/m$.

% -----------------------------------------------------------------------------
\subsection{Application to Remote Sensing Tasks}
\label{subsec:tasks}
The grouping score and the partition are label-free at test-time and identical across tasks, only the nonconformity score and the coverage event differ.

\smallskip\noindent\textbf{Single-label classification.}
$s(X,y)=1-f_y(X)$ with softmax outputs and $\mathcal{C}(X)$ covers when $Y\in\mathcal{C}(X)$.

\smallskip\noindent\textbf{Change detection.}
A sample consists of a co-registered patch pair, the two acquisitions stacked
along the channel axis, with a binary label taken from the change mask. The
outputs are those of a two-class softmax, so the task is the single-label case
with $C=2$, with $s(X,y)=1-f_y(X)$ and coverage when $Y\in\mathcal{C}(X)$.

\smallskip\noindent\textbf{Multi-label classification.}
With $L$ independent sigmoid outputs and true label set $\mathcal{P}(X)$, we
take the coverage event to be that all true labels are retained,
$\mathcal{P}(X)\subseteq\mathcal{C}(X)$. That event occurs exactly when the
worst-scoring true label lies below the threshold, so the per-sample nonconformity score is
\begin{equation}
    s(X)=\max_{l\in\mathcal{P}(X)}\bigl(1-f_l(X)\bigr),
    \label{eq:multilabel_score}
\end{equation}
and $\mathcal{C}(X)=\{l: f_l(X)\ge 1-\hat q_{k}\}$. This is the \emph{strictest}
of the available criteria: a single poorly detected label forces the threshold
upwards for the entire sample.

\section{Experimental Setup}
\label{sec:setup}

\subsection{Datasets}
\label{subsec:datasets}
Table~\ref{tab:datasets} lists the datasets, spanning airborne and spaceborne sensors with spectral dimensionalities from 3 to 103 bands, ground resolution ranging from 0.1 m to 60 m and label cardinalities from 2 in OSCD\cite{daudt2018urban} to 60 in MLRSNet\cite{qi2020mlrsnet}, being evaluated over three remote sensing tasks.

Wherever a benchmark provides an official split, it is used: MLRSNet and BigEarthNet v2\cite{clasen2024reben} through their published train, validation and test splits and OSCD\cite{daudt2018urban}  through its scene split, whose evaluation scenes are halved into calibration and test. EuroSAT MS\cite{helber2019eurosat} has no official partition and is divided by a random split stratified by class into 60\% for training, 20\% for conformal calibration and 20\% for test. Pavia University targets the same proportions, but is divided spatially by blocks, so the realized proportions follow the distribution of labelled pixels. The validation split serves as the conformal calibration set throughout and Table~\ref{tab:datasets} gives the resulting calibration sizes and totals samples used.

For the window benchmarks the scene is first partitioned into non-overlapping blocks, which are assigned either to training or to conformal evaluation, so they are disjoint. Within each block, windows are extracted centered on a regular grid whose step equals the window side $P$, so no two samples share a pixel and each window takes the label of its center pixel. The $9\times9$ window side is the default used unless stated otherwise, with ablations in supplementary. The calibration and test sets are drawn from the conformal evaluation blocks.

\begin{table*}[t]
\centering
\caption{Datasets. \emph{Sample} indicates whether a sample is a labelled pixel together with its spatial window, or an entire scene. Bands for OSCD are the 13 Sentinel-2 bands of each of the two acquisitions, stacked. BigEarthNet
v2 omits the cirrus band, hence 12 bands rather than 13. Ground sampling distance (GSD), measures distance between pixel centers on the ground. $|\mathcal{D}_{\mathrm{cal}}|$ is the conformal calibration set size. The sample size column lists the window sides evaluated, the first being the default used unless stated otherwise and for scene samples it is the side of the scene. MLRSNet and BigEarthNet v2 are subsampled from 109,161 and 549,488 samples respectively, subsampling is described in Section~\ref{subsec:datasets}.}
\label{tab:datasets}
\renewcommand{\arraystretch}{1.2}
\setlength{\tabcolsep}{6.3pt}
{\scriptsize
\begin{tabular}{llcccclrl}
\toprule
\textbf{Dataset} & \textbf{Sensor} & \textbf{Bands} & \textbf{Labels} &
\textbf{GSD} & \textbf{Sample} & \textbf{$|\mathcal{D}_{\mathrm{cal}}|$} & \textbf{Total samples} & \textbf{Task} \\
\midrule
MLRSNet \cite{qi2020mlrsnet}          & Optical Satellite \& Aerial RGB & 3 & 60 & 0.1--10\,m & scene (64) & 6,000 & 24,000 & multi-label classification \\
BigEarthNet v2 \cite{clasen2024reben} & Sentinel-2 & 12 & 19 & 10--60\,m & scene (120) & 6,000 & 24,000 & multi-label classification \\
OSCD \cite{daudt2018urban}            & Sentinel-2 & 13 & 2 & 10--60\,m & window (9, 15, 31) & 18,778 & 117,103 & change detection \\
EuroSAT MS \cite{helber2019eurosat}   & Sentinel-2 & 13 & 10 & 10--60\,m & scene (64) & 5,400 & 27,000 & single-label classification \\
Pavia University \cite{pavia}         & ROSIS & 103 & 9 & 1.3\,m & window (9, 15, 31) & 3,757 & 19,033 & single-label classification \\
\bottomrule
\end{tabular}}
\end{table*}

\smallskip\noindent\textbf{Subsampling and its justification.}
Evaluating the full grid of 16,000 configurations (five datasets, four backbones, four corruptions, four SNR severities and up to fifty calibration draws) is computationally prohibitive on the larger datasets, principally because the Jacobian cost scales with the label cardinality ~\eqref{eq:subsampled_frobenius}. A subset is therefore drawn within the official splits for the two multi-label datasets, preserving their relative sizes: 24,000 patches of MLRSNet and 24,000 of BigEarthNet v2. The remaining three datasets are used in full.

This follows established practice on these datasets. Mommert \emph{et al.}~\cite{mommert2023bene} construct nested subsets of BigEarthNet v2 and report that classification performance increases only marginally between 20$\%$ of the data and the full dataset, adopting the 20$\%$ subset for all subsequent experiments. Escofet \emph{et al.}~\cite{scheibenreif2025finetune} draw a subset of reBEN (7k), an order of magnitude smaller than the one used here, on the explicit grounds that repeated fine-tuning on the full dataset is computationally infeasible. Sampling is uniform within each official split rather than stratified by label, so the label distribution of the subset matches that of the full
dataset in expectation.

The argument that matters for the present work, however, is not the accuracy of the models, but the validity of the conformal procedure, which depends on the size of the \emph{calibration} set, see Table ~\ref{tab:datasets}. Furthermore, the coverage attained by split CP on a finite calibration set is itself random, following a Beta distribution whose spread decreases with the calibration size \cite{angelopoulos2026theoretical,angelopoulos2021gentle} and a single draw may fall below the nominal level. A calibration set of the order of a thousand samples suffices for it to concentrate around the $1-\alpha$ nominal level \cite{angelopoulos2026theoretical}.

\subsection{Backbones}
\label{subsec:models}
Four model architectures are considered (Table~\ref{tab:performance}), all frozen after training. They differ in inductive bias, number of parameters and pretraining, which permits the model-agnosticism of the framework to be assessed. All models are initialized from pretrained weights and fine-tuned end-to-end on each dataset, with a smaller learning rate for the pretrained transformers than for the convolutional neural networks. 

CNNs are applied at the native resolution of each dataset. The two foundational models require a fixed input size and since SpectralGPT is pretrained on the 12 Sentinel-2 bands at a fixed input size, each dataset is mapped onto that configuration. For the 13-band datasets, EuroSAT MS and OSCD, have the Sentinel-2 Band 10 (cirrus band) removed, which leaves
exactly the 12 bands of BigEarthNet v2. Pavia University, with 103 bands, is projected onto 12 principal components by a PCA fitted on the training split, retaining 99.9\,\% of the spectral variance. The 3 channels of MLRSNet are stacked to form the required 12 channels input.

\begin{table}[!t]
\centering
\caption{Classifier performance under Gaussian corruption, averaged over
calibration draws. Accuracy is reported for the single-label datasets,
micro-F1 for the multi-label datasets and the $F_1$ score of the change class
for OSCD. No CP method is involved. SpectralGPT shows the least robustness.}
\label{tab:performance}
\renewcommand{\arraystretch}{1.15}
{\footnotesize
\begin{tabular*}{\columnwidth}{@{\extracolsep{\fill}}lcccc@{}}
\toprule
\multicolumn{5}{l}{\textit{EuroSAT MS, accuracy}} \\
 & \textbf{40\,dB} & \textbf{20\,dB} & \textbf{10\,dB} & \textbf{5\,dB} \\
ResNet-50 \cite{he2016deep} & 0.982 & 0.980 & 0.874 & 0.416 \\
MobileNetV4-S \cite{qin2024mobilenetv4} & 0.966 & 0.966 & 0.945 & 0.844 \\
DINOv3 (SAT-493M) \cite{simeoni2025dinov3} & 0.981 & 0.980 & 0.951 & 0.788 \\
SpectralGPT \cite{hong2024spectralgpt} & 0.978 & 0.899 & 0.187 & 0.109 \\
\midrule
\multicolumn{5}{l}{\textit{Pavia University, accuracy}} \\
 & \textbf{20\,dB} & \textbf{10\,dB} & \textbf{0\,dB} & $\mathbf{-10}$\,\textbf{dB} \\
ResNet-50 & 0.844 & 0.842 & 0.821 & 0.715 \\
MobileNetV4-S & 0.831 & 0.828 & 0.811 & 0.701 \\
DINOv3 (SAT-493M) & 0.893 & 0.875 & 0.747 & 0.530 \\
SpectralGPT & 0.955 & 0.831 & 0.327 & 0.138 \\
\midrule
\multicolumn{5}{l}{\textit{BigEarthNet v2, micro-F1}} \\
 & \textbf{40\,dB} & \textbf{20\,dB} & \textbf{10\,dB} & \textbf{5\,dB} \\
ResNet-50 & 0.684 & 0.672 & 0.454 & 0.234 \\
MobileNetV4-S & 0.668 & 0.660 & 0.527 & 0.402 \\
DINOv3 (SAT-493M) & 0.684 & 0.684 & 0.679 & 0.646 \\
SpectralGPT & 0.691 & 0.668 & 0.400 & 0.187 \\
\midrule
\multicolumn{5}{l}{\textit{MLRSNet, micro-F1}} \\
 & \textbf{40\,dB} & \textbf{20\,dB} & \textbf{10\,dB} & \textbf{5\,dB} \\
ResNet-50 & 0.843 & 0.808 & 0.552 & 0.275 \\
MobileNetV4-S & 0.810 & 0.793 & 0.652 & 0.484 \\
DINOv3 (SAT-493M) & 0.610 & 0.606 & 0.520 & 0.472 \\
SpectralGPT & 0.575 & 0.575 & 0.565 & 0.544 \\
\midrule
\multicolumn{5}{l}{\textit{OSCD, $F_1$ of the change class}} \\
 & \textbf{20\,dB} & \textbf{10\,dB} & \textbf{0\,dB} & $\mathbf{-10}$\,\textbf{dB} \\
ResNet-50 & 0.411 & 0.408 & 0.364 & 0.202 \\
MobileNetV4-S & 0.342 & 0.335 & 0.287 & 0.179 \\
DINOv3 (SAT-493M) & 0.463 & 0.456 & 0.193 & 0.108 \\
SpectralGPT & 0.198 & 0.151 & 0.133 & 0.121 \\
\bottomrule
\end{tabular*}
}
\end{table}

\begin{table*}[!t]
\centering
\caption{Validity under perturbation pooled over all tasks. A cell is one (configuration, corruption type) pair averaged over calibration draws and the figure in brackets is the share of those cells whose coverage reaches the nominal $0.95$. Bold highlighting best-performing at each column. \emph{ Information Required} states what each method needs at deployment, beyond the clean calibration set. The Mondrian proxy variants need only the type of corruption, which is applied to a held-out portion of the calibration data, whereas the weighted baselines need samples drawn from the shifted distribution $P_{\mathrm{test}}$. \emph{Stability} is the mean range (max-min) of coverage across the SNR sweep, so smaller is better. \emph{Empty sets} gives the mean rate of empty prediction sets, with the worst single configuration in brackets.}
\label{tab:validity}
\renewcommand{\arraystretch}{1.2}
\setlength{\tabcolsep}{4pt}
\resizebox{\textwidth}{!}{%
\begin{tabular}{llccccrl}
\toprule
\textbf{Method} & \textbf{Information Required} & \multicolumn{4}{c}{\textbf{Mean coverage~(\% cells with coverage $\geq 0.95$)}} & \textbf{Stability} & \textbf{Empty sets} \\
\cmidrule(lr){3-6}
 & & \textbf{Gauss.} & \textbf{Shot} & \textbf{Impulse} & \textbf{Stripe} & & \\
\midrule
Split CP & --- & 0.814~(19\,\%) & 0.847~(19\,\%) & 0.814~(21\,\%) & 0.819~(11\,\%) & 0.353 & 4.2\,\%~(max 85\,\%) \\
Mondrian-$\rho$ (ours) & --- & 0.879~(56\,\%) & 0.902~(62\,\%) & 0.879~(62\,\%) & 0.894~(39\,\%) & 0.231 & 1.0\,\%~(max 92\,\%) \\
Mondrian + proxy (ours) & corruption type & 0.959~(64\,\%) & 0.955~(75\,\%) & 0.952~(73\,\%) & \textbf{0.943~(62\,\%)} & 0.053 & 0.5\,\%~(max 11\,\%) \\
Mondrian + proxy refit (ours) & corruption type and SNR severity & \textbf{0.956~(89\,\%)} & \textbf{0.953~(85\,\%)} & \textbf{0.953~(83\,\%)} & 0.939~(53\,\%) & \textbf{0.030} & \textbf{0.5\,\%~(max 9\,\%)} \\
WCP (frozen) & test inputs & 0.944~(41\,\%) & 0.942~(37\,\%) & 0.941~(35\,\%) & 0.939~(30\,\%) & 0.032 & 0.7\,\%~(max 13\,\%) \\
WCP (refit) & test inputs and SNR severity & 0.946~(41\,\%) & 0.944~(36\,\%) & 0.941~(36\,\%) & 0.934~(27\,\%) & 0.034 & 0.6\,\%~(max 7\,\%) \\
\bottomrule
\end{tabular}}
\end{table*}

\subsection{Corruption Models}
\label{subsec:corruptions}

Four corruptions are simulated (Table~\ref{tab:perturbations}), all calibrated to the same noise power $P_{\text{noise}} = P_{\text{signal}}/10^{\mathrm{SNR}/10}$, with $P_{\text{signal}}$ the mean squared value of the clean bands, so that a given
SNR injects the same relative energy irrespective of the corruption type and dataset. Corruption types differ only in how that energy is distributed. Each corruption has one parameter that sets its power and the mean squared difference between the corrupted and the clean values is a known function of that parameter, so it is set to the value at which the difference equals $P_{\text{noise}}$: the standard deviation for Gaussian noise, the Poisson scale for shot noise, the fraction of values replaced by a saturation level for impulse noise and the standard deviation of the per-column offset for striping, which is constant along each column and shared across bands. Corruptions are applied to the test samples. The calibration set remains clean, except in the Mondrian proxy variants, where a subset of the calibration is corrupted. For change detection only the second acquisition $t_2$ is corrupted, the first, $t_1$, being the clean reference. The SNR sweep is shifted towards higher noise for the window benchmarks, whose accuracy is barely affected at 40 and 20\,dB, see Table~\ref{tab:performance}.

\subsection{Implementation}
\label{subsec:implementation}
Python 3.11.6 and PyTorch 2.14.0 with CUDA 13.0. The encoder of the autoencoder~\eqref{eq:ae_error} is two convolutions with
batch normalization into a latent of 32 channels and the decoder applies the
same two layers in reverse. The exact Jacobian~\eqref{eq:exact_frobenius} requires one backward pass per label, which is costly on the multi-label datasets, so the estimator of~\eqref{eq:subsampled_frobenius} with $m=10$ is used for the transformer backbones there. The target coverage level is set to $1 - \alpha=0.95$, with ablations for other values.

Density ratios are estimated with KLIEP~\cite{sugiyama2008direct}, using the \texttt{densratio} package\footnote{Version 0.4.0, official documentation at \url{https://pypi.org/project/densratio/}} with automatic parameter fitting, applied directly to the embeddings. These ratios are estimated on the embeddings rather than on the raw inputs, a dimensionality reduction that the classifier provides at no extra cost and without which the estimate in several thousand dimensions would be simply unusable and unstable. This choice favours the weighted CP baselines.

A \emph{configuration} is one combination of dataset, backbone, corruption type and severity, over which fifty calibration draws are averaged. A \emph{calibration draw} is taken as one random partition of the conformal evaluation pool into a calibration set and a test set of the sizes given in Table~\ref{tab:datasets}, with the trained model, the training split and the corruption held fixed. Fifty draws are used, at which point the standard error of the coverage is at
most $0.008$, an order of magnitude below the coverage gaps this work reports (Fig.S1, supplementary).

Test labels are used only to compute the reported metrics, never to select any hyperparameter. Experiments were run on the CARA high-performance computing cluster of the German Aerospace Center (DLR), using NVIDIA H100 and A100 accelerators, one configuration per task. Code, trained weights and the sample indices used for each benchmark will be made publicly available upon publication.

\begin{figure*}[t]
\centering
\includegraphics[width=\textwidth]{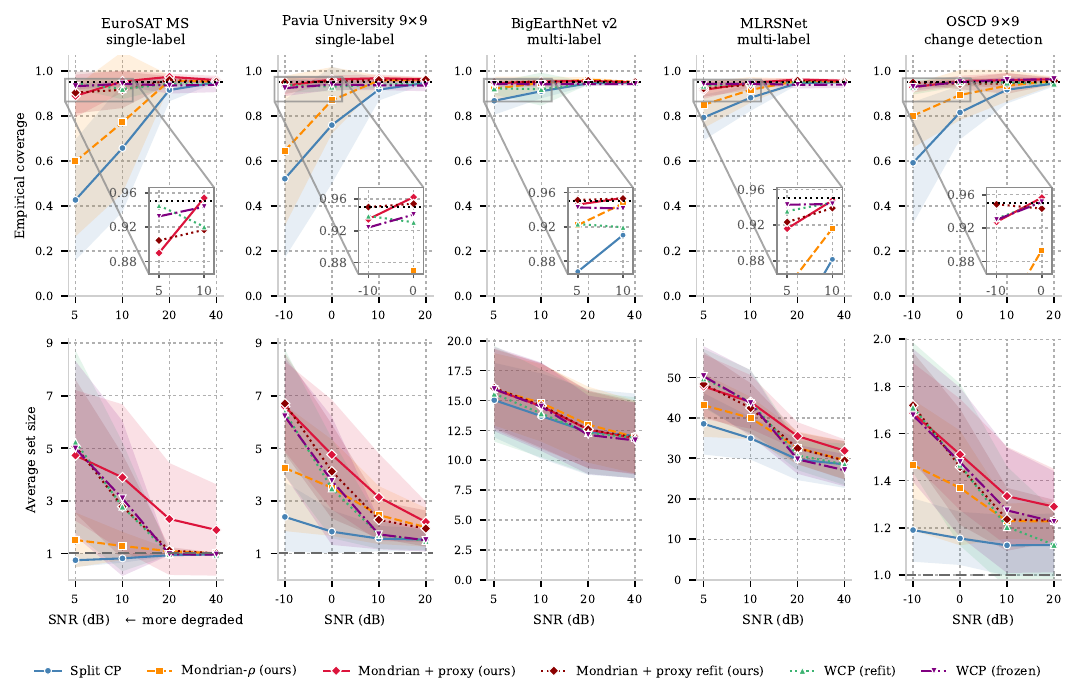}\\[6pt]
\caption{Coverage (top) and average set size (bottom) under increasing degradation. Each curve is the mean over all backbones and corruption models for that dataset with the shaded band as one standard deviation. The dotted line marks the nominal level $1-\alpha=0.95$. The inset shows the two most degraded levels. Single-label panels show dashed line at a set size of one, marking a singleton prediction. Average set size increases reflecting the predictive uncertainty of the model quantified by CP.}
\label{fig:task_agg}
\end{figure*}

% =============================================================================
\section{Results}
\label{sec:results}

\begin{figure*}[!t]
  \centering
  \includegraphics[width=\textwidth]{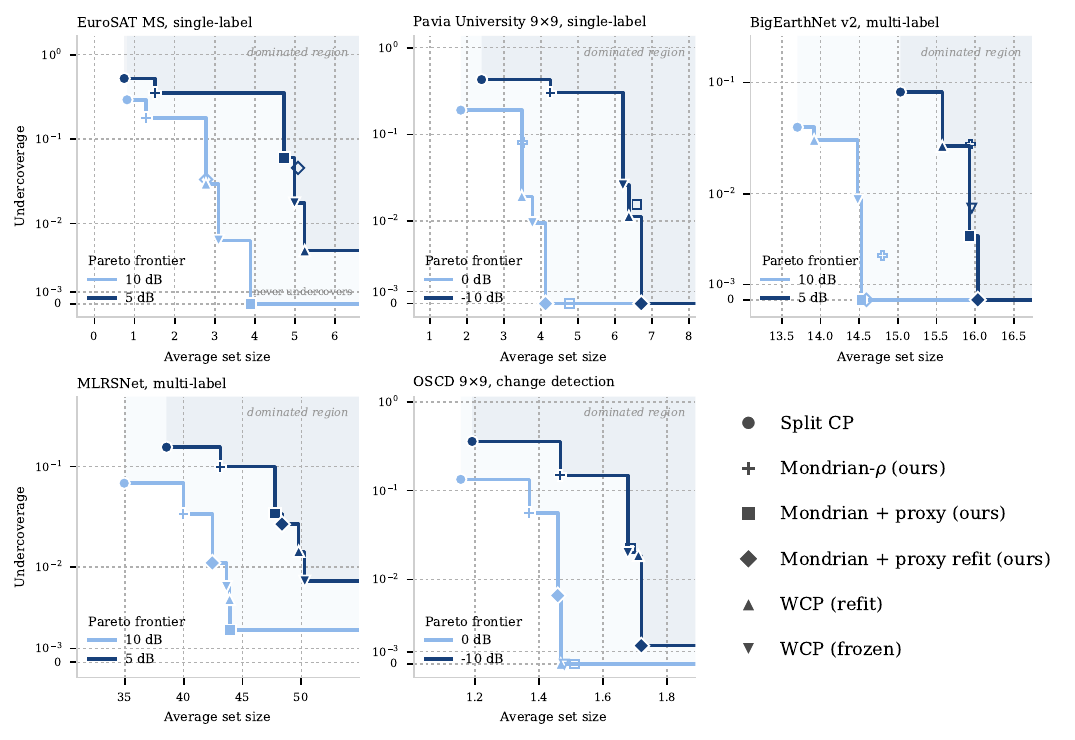}
  \caption{Coverage--efficiency trade-off per dataset at the two most severe
SNR levels. Two quantities are to be minimized at the same time: undercoverage (symlog scale) and average set size. Undercoverage is $\max(0,\, (1 - \alpha) - \mathrm{mean\ coverage})$, here $\alpha=0.05$, at zero a method never undercovers. Both axes are lower-is-better. Methods are compared through the \emph{Pareto frontier}\cite{miettinen1998nonlinear}, a multi-objective optimized frontier joining those points at each severity level with the shaded area above these showing the underperformant region (unfilled markers). Each method is averaged over the four backbones and the four corruption models. The proxy variants hold the lowest undercoverage in seven out of the ten dataset and severity combinations, being optimal solutions, exceptions on EuroSAT MS and MLRSNet at their most severe level and OSCD where they closely match.}
  \label{fig:pareto}
\end{figure*}

\subsection{Robustness under distribution shift}
As theoretically expected, Split CP ceases to be valid under covariate shift. Pooled over the five datasets, its mean coverage lies between $0.814$ and $0.847$ according to the corruption and it attains the nominal level in between 11$\%$ and 21$\%$ of configurations (Table~\ref{tab:validity}). Its coverage varies by 0.353 over the course of a SNR sweep. Figure~\ref{fig:task_agg} shows this coverage loss, which is monotone in severity and present on all five datasets.

Conditioning on $\rho$ recovers part of it. Mondrian-$\rho$ raises the mean coverage to between $0.879$ and $0.902$ and the proportion of valid configurations to between 39$\%$ and 62$\%$ and it reduces the mean range of coverage over the SNR sweep to $0.231$. It does not fully restore validity. Its coverage resembles that of split CP downwards at the more SNR severe levels and at 10 dB it averages $0.906$ across the five datasets (Table~\ref{tab:efficiency}).

Conformal validity is robustly, across SNR severities, restored once recalibrating through the proxies. Mondrian with the proxy attains a mean coverage between $0.943$ and $0.959$ and varies by $0.053$ over the SNR sweep. The refitted variant varies by only $0.030$, making it the most stable across methods, and attains the nominal level in 89$\%$ (highest) of configurations under Gaussian noise versus 19$\%$ for split CP.

The weighted baselines behave unlike either group. Their mean coverage is close to nominal, between $0.934$ and $0.946$, yet they attain it in only 27$\%$ to 41$\%$ of configurations. They settle just below the target rather than failing outright, which the mean and the proportion of valid configurations shows. A subtle, however important difference for safety-critical applications.

Striping is the most demanding corruption for every method considered, yielding the lowest proportion of valid configurations in all six rows of Table~\ref{tab:validity}, from 11$\%$ for split CP to 62$\%$ for Mondrian with proxy. It is the only corruption that is spatially structured, rather than independent across pixels.

Both corrected variants require a proxy, which raises the question of how closely that proxy must correspond to the corruption encountered. Table~\ref{tab:proxy_ablation} indicates that the correspondence need not be close. Calibrating the proxy on all four corruption types together, or on a type other than the one seen at test time, leaves coverage unchanged to within one standard deviation at every SNR severity level. At 5 dB the mismatched proxy attains $0.955$ against $0.933$ for the matched one, a difference smaller than the variation across calibration draws. Table~\ref{tab:grouping_ablation} shows the gain is attributable to $\rho$ rather than data partitioning, since randomizing group assignment, while preserving the group cardinalities, \emph{random Mondrian}, lowers coverage to $ 0.782$.

\begin{table*}[t]
\centering
\caption{Empirical Coverage (below the nominal level are in bold; better method \emph{not bold}) and average set size (in brackets) across backbones, Gaussian corruption at 10\,dB, $\alpha=0.05$ over 50 calibration draws. Mondrian proxy variants hold the coverage guarantee in more configurations than any other method. In EuroSAT MS with SpectralGPT and in MLRSNet with ResNet-50, the lack of robustness of the backbone under degraded inputs is reflected in every method and the one that reaches the nominal level, does so with sets that span most of the label space.}
\label{tab:backbones}
\renewcommand{\arraystretch}{1.2}
\setlength{\tabcolsep}{3pt}
{\scriptsize
\begin{tabular}{llcccccc}
\toprule
\textbf{Dataset} & \textbf{Backbone} & \textbf{Split CP} & \textbf{Mondrian-$\rho$ (ours)} & \textbf{+ proxy (ours)} & \textbf{+ proxy refit (ours)} & \textbf{WCP (frozen)} & \textbf{WCP (refit)} \\
\midrule
\multirow{4}{*}{Pavia University}   & ResNet-50 & 0.950$\pm$0.005~(2.14) & 0.977$\pm$0.008~(4.35) & 0.960$\pm$0.006~(2.70) & 0.967$\pm$0.006~(3.14) & \textbf{0.941$\pm$0.003}~(1.87) & \textbf{0.942$\pm$0.003}~(1.87) \\
                         & MobileNetV4-S & \textbf{0.947$\pm$0.007}~(1.63) & 0.971$\pm$0.010~(2.61) & 0.960$\pm$0.009~(1.97) & 0.968$\pm$0.009~(2.49) & 0.952$\pm$0.004~(1.73) & 0.951$\pm$0.003~(1.72) \\
                         & DINOv3 (SAT-493M) & \textbf{0.943$\pm$0.008}~(1.36) & 0.963$\pm$0.019~(1.86) & 0.961$\pm$0.007~(1.68) & 0.967$\pm$0.008~(1.83) & \textbf{0.949$\pm$0.008}~(1.44) & \textbf{0.948$\pm$0.008}~(1.42) \\
                         & SpectralGPT & \textbf{0.792$\pm$0.024}~(0.92) & \textbf{0.928$\pm$0.032}~(1.49) & 0.997$\pm$0.003~(6.07) & 0.960$\pm$0.007~(1.79) & 0.953$\pm$0.023~(1.71) & \textbf{0.948$\pm$0.018}~(1.60) \\
\midrule
\multirow{4}{*}{EuroSAT MS} & ResNet-50 & \textbf{0.747$\pm$0.010}~(0.80) & \textbf{0.930$\pm$0.014}~(1.57) & 0.995$\pm$0.001~(6.17) & 0.961$\pm$0.005~(2.51) & \textbf{0.941$\pm$0.013}~(1.77) & \textbf{0.942$\pm$0.006}~(1.68) \\
                         & MobileNetV4-S & \textbf{0.920$\pm$0.006}~(0.95) & \textbf{0.947$\pm$0.007}~(1.01) & 0.963$\pm$0.006~(1.18) & 0.960$\pm$0.006~(1.07) & 0.952$\pm$0.002~(1.02) & 0.953$\pm$0.002~(1.02) \\
                         & DINOv3 (SAT-493M) & \textbf{0.885$\pm$0.014}~(0.90) & 0.983$\pm$0.007~(1.22) & 0.989$\pm$0.003~(1.64) & 0.983$\pm$0.004~(1.35) & \textbf{0.922$\pm$0.007}~(0.95) & \textbf{0.917$\pm$0.014}~(0.94) \\
                         & SpectralGPT & \textbf{0.149$\pm$0.002}~(0.89) & \textbf{0.181$\pm$0.005}~(0.91) & \textbf{0.854$\pm$0.014}~(7.64) & \textbf{0.758$\pm$0.014}~(6.51) & 0.954$\pm$0.001~(8.61) & \textbf{0.828$\pm$0.030}~(7.55) \\
\midrule
\multirow{4}{*}{BigEarthNet v2} & ResNet-50 & \textbf{0.893$\pm$0.021}~(16.85) & \textbf{0.915$\pm$0.033}~(17.14) & 0.962$\pm$0.004~(17.84) & 0.955$\pm$0.007~(17.77) & \textbf{0.939$\pm$0.008}~(18.06) & \textbf{0.898$\pm$0.094}~(16.91) \\
                         & MobileNetV4-S & \textbf{0.916$\pm$0.005}~(17.49) & 0.964$\pm$0.031~(18.27) & 0.961$\pm$0.005~(17.68) & 0.956$\pm$0.006~(17.74) & \textbf{0.926$\pm$0.002}~(17.73) & \textbf{0.926$\pm$0.002}~(17.73) \\
                         & DINOv3 (SAT-493M) & 0.952$\pm$0.003~(9.43) & 0.963$\pm$0.011~(10.23) & 0.953$\pm$0.004~(9.57) & 0.955$\pm$0.003~(9.66) & 0.950$\pm$0.002~(9.33) & \textbf{0.946$\pm$0.003}~(9.19) \\
                         & SpectralGPT & \textbf{0.889$\pm$0.007}~(11.61) & 0.960$\pm$0.025~(14.31) & 0.950$\pm$0.005~(13.66) & 0.958$\pm$0.004~(14.01) & 0.950$\pm$0.003~(13.75) & \textbf{0.945$\pm$0.012}~(13.60) \\
\midrule
\multirow{4}{*}{MLRSNet} & ResNet-50 & \textbf{0.724$\pm$0.010}~(29.18) & \textbf{0.765$\pm$0.031}~(34.70) & \textbf{0.910$\pm$0.008}~(53.49) & \textbf{0.892$\pm$0.010}~(50.58) & 0.950$\pm$0.002~(58.32) & \textbf{0.949$\pm$0.006}~(58.24) \\
                         & MobileNetV4-S & \textbf{0.897$\pm$0.007}~(43.42) & \textbf{0.912$\pm$0.067}~(45.79) & 0.950$\pm$0.005~(50.18) & \textbf{0.949$\pm$0.008}~(49.85) & \textbf{0.935$\pm$0.002}~(49.47) & \textbf{0.932$\pm$0.004}~(48.93) \\
                         & DINOv3 (SAT-493M) & \textbf{0.867$\pm$0.007}~(33.87) & 0.954$\pm$0.032~(42.97) & 0.962$\pm$0.005~(44.43) & 0.956$\pm$0.007~(43.55) & \textbf{0.946$\pm$0.004}~(41.91) & \textbf{0.943$\pm$0.007}~(41.56) \\
                         & SpectralGPT & \textbf{0.935$\pm$0.004}~(32.99) & 0.957$\pm$0.016~(37.08) & 0.957$\pm$0.005~(36.32) & 0.956$\pm$0.005~(36.27) & \textbf{0.942$\pm$0.002}~(34.06) & \textbf{0.941$\pm$0.002}~(33.91) \\
\midrule
\multirow{4}{*}{OSCD}    & ResNet-50 & \textbf{0.949$\pm$0.002}~(1.02) & 0.970$\pm$0.002~(1.15) & 0.967$\pm$0.002~(1.15) & 0.972$\pm$0.002~(1.15) & 0.950$\pm$0.002~(1.02) & \textbf{0.946$\pm$0.002}~(1.01) \\
                         & MobileNetV4-S & \textbf{0.948$\pm$0.002}~(1.15) & 0.951$\pm$0.003~(1.21) & 0.962$\pm$0.002~(1.27) & 0.955$\pm$0.002~(1.23) & 0.962$\pm$0.019~(1.33) & 0.950$\pm$0.001~(1.16) \\
                         & DINOv3 (SAT-493M) & \textbf{0.944$\pm$0.003}~(1.02) & 0.981$\pm$0.007~(1.19) & 0.980$\pm$0.001~(1.18) & 0.970$\pm$0.005~(1.10) & 0.973$\pm$0.002~(1.10) & 0.952$\pm$0.005~(1.03) \\
                         & SpectralGPT & \textbf{0.828$\pm$0.004}~(1.36) & \textbf{0.831$\pm$0.007}~(1.37) & \textbf{0.943$\pm$0.004}~(1.78) & \textbf{0.894$\pm$0.005}~(1.52) & 0.958$\pm$0.006~(1.64) & \textbf{0.942$\pm$0.005}~(1.59) \\
\bottomrule
\end{tabular}}
\end{table*}

\subsection{Methods compared}
Fig.~\ref{fig:occupancy} provides the Mondrian mechanism: as the SNR decreases, the occupancy of the partition migrates from the lower groups towards the upper ones (most degraded samples), which is direct evidence that $\rho$ orders samples by degradation without having observed either the corruption or the labels. The studied methods divide into three groups by the information they require and Tables~\ref{tab:validity} and~\ref{tab:efficiency} report what each obtains in return.

The methods form a hierarchy in the information they require. Mondrian-$\rho$ requires nothing beyond the calibration set. Mondrian with the proxy requires the type of corruption, but not its severity and that type can be determined blindly from the imagery~\cite{lukin2011methods}. Table~\ref{tab:proxy_ablation} indicates that even this requirement is weak, since calibrating the proxy on all four corruption types together or on a type different than the one encountered at test time, leaves coverage unchanged to within one standard deviation at every SNR severity level. The refitted variant additionally requires the severity, which is itself estimable from the imagery, since the noise power of an imaging spectrometer can be recovered without a clean reference~\cite{gao1993operational,bioucasdias2008hyperspectral}. Weighted conformal prediction requires samples drawn from the shifted distribution and its refitted variant the test inputs themselves at each SNR level. The Mondrian partition therefore requires no density-ratio estimation, no absolute continuity and no samples from the shifted distribution. It consists of a ranking statistic of the input,  $\rho$, an isotonic fit on the calibration set and one threshold per group, at a cost of one forward and $m\le C$ backward passes per sample of~\eqref{eq:subsampled_frobenius}.

In contrast, the order in which the methods require information is not the order in which they better perform. Averaged over the five datasets and SNR all levels, Mondrian with the proxy attains a mean coverage of $0.956$ and is valid in between 62$\%$ and 75$\%$ of configurations according to the corruption and Mondrian with proxy refit achieving mean coverage of $0.943$ with 53$\%$ and 89$\%$ valid configurations, against $0.945$ and between 30$\%$ and 41$\%$ for the frozen weighted baseline and $0.935$ and between 27$\%$ and 41$\%$ for the refitted one (Tables~\ref{tab:validity} and~\ref{tab:efficiency}). The partition therefore attains the nominal level more frequently than either baseline, while requiring strictly less information at deployment, nor refitting the density ratio on the test inputs, which renders the procedure transductive.

This mode of inference distinction follows from the conditions the two constructions impose. Weighted conformal prediction requires the test distribution to be absolutely continuous with respect to the calibration distribution. Where a corruption displaces samples beyond that support the density ratio is undefined and no reweighting restores coverage. The Mondrian partition imposes no such condition, as a sample lying beyond the calibration support is assigned by its score to the uppermost group and receives the threshold of that group.

Validity is obtained at the cost of set size efficiency, reflecting the increased predictive uncertainty of the model. Mondrian with the proxy returns sets $2.23$ times larger than those of split CP at 10 dB, while proxy refit $1.73$, against $1.80$ and $1.71$ for the weighted baselines, neither of which attains the nominal level and a $1.31$ factor for Mondrian-$\rho$, which attains $0.906$, see Table ~\ref{tab:efficiency}. Figure~\ref{fig:pareto} represents this exchange directly, placing the methods on the plane of average set size against mean undercoverage at the two most SNR-degraded levels of each dataset. Split CP occupies the top-left end of the Pareto frontier in every panel. The region in which undercoverage falls below $10^{-2}$ is attained only by the proxy-based and weighted variants and in four of the five panels the Pareto frontier at the more severe level terminates at Mondrian with the refitted proxy.

The relative set size required for validity varies considerably across datasets. It is a factor of $1.06$ on BigEarthNet v2 to $5.27$ on EuroSAT MS. The lower row of Figure~\ref{fig:task_agg} exhibits the same contrast, the six methods being almost indistinguishable in set size on the multi-label datasets and separating by a factor of three on EuroSAT MS at 5 dB.

\begin{table*}[!t]
\centering
\caption{Relative prediction set sizes at 10\,dB. The
unit of aggregation is one configuration, that is one (dataset, backbone,
corruption), averaged over its calibration draws. For each configuration the
set size of a method is divided by that of split CP on the same configuration
and the entries give the mean of those ratios over the sixteen configurations
of each dataset, with the mean coverage in brackets. The coverage of split CP is given on the left, with the standard
deviation taken across those sixteen configurations. In bold, the smallest relative set size among the methods that reach the nominal level in that row.
Requiring strictly less information than the weighted baselines, which need samples
from the shifted distribution, the proxy refit variant stay close to the nominal level
across datasets, at a modest cost in set size efficiency.}
\label{tab:efficiency}
\renewcommand{\arraystretch}{1.2}
\setlength{\tabcolsep}{3pt}
{\scriptsize
\begin{tabular*}{\textwidth}{@{\extracolsep{\fill}}lccccccc@{}}
\toprule
\textbf{Dataset} & \multicolumn{2}{c}{\textbf{Split CP}} & \multicolumn{5}{c}{\textbf{Set size relative to split CP~(coverage)}} \\
\cmidrule(lr){2-3} \cmidrule(lr){4-8}
 & \textbf{Coverage} & \textbf{Size} & \textbf{Mondrian-$\rho$ (ours)} & \textbf{+ proxy (ours)} & \textbf{+ proxy refit (ours)} & \textbf{WCP (frozen)} & \textbf{WCP (refit)} \\
\midrule
EuroSAT MS & 0.657$\pm$0.275 & 0.81 & 1.67~(0.772) & \textbf{5.27}~(0.954) & 3.78~(0.917) & 4.43~(0.944) & 4.07~(0.921) \\
Pavia University & 0.917$\pm$0.047 & 1.56 & 1.54~(0.958) & 2.35~(0.968) & \textbf{1.47}~(0.960) & 1.13~(0.937) & 1.12~(0.939) \\
BigEarthNet v2 & 0.910$\pm$0.031 & 13.70 & 1.09~(0.947) & \textbf{1.06}~(0.954) & 1.07~(0.953) & 1.06~(0.941) & 1.02~(0.920) \\
MLRSNet & 0.882$\pm$0.057 & 34.94 & 1.15~(0.916) & 1.27~(0.948) & 1.23~(0.939) & 1.27~(0.944) & 1.28~(0.945) \\
OSCD & 0.917$\pm$0.059 & 1.13 & 1.10~(0.935) & 1.18~(0.959) & 1.10~(0.945) & \textbf{1.13}~(0.961) & 1.06~(0.949) \\
\midrule
All datasets & 0.857$\pm$0.101 & \ph & 1.31~(0.906) & \textbf{2.23}~(0.956) & 1.73~(0.943) & 1.80~(0.945) & 1.71~(0.935) \\
\bottomrule
\end{tabular*}
}
\end{table*}

\subsection{Model-agnostic across remote sensing tasks}

\smallskip\noindent\textbf{Single-label classification.}

The spread between backbones is wider on the single-label datasets and is not visible before degradation. On EuroSAT MS, the backbones lie within $1.6$ points of accuracy of one another on clean imagery and at 10 dB SpectralGPT has fallen to $0.187$ against $0.874$ and above for the rest (Table~\ref{tab:performance}). 

Across the eight single-label configurations in Table~\ref{tab:backbones}, the two proxy variants fall below the nominal level once each, against four times for the frozen weighted baseline and six times for the refit one, with split CP and Mondrian-$\rho$ failing seven and four times. Most of the weighted shortfalls are marginal, between $0.941$ and $0.949$, but two are not, at
$0.917$ for DINOv3 on EuroSAT MS and $0.828$ for SpectralGPT on the same benchmark. The proxy pays for that reliability in width, with sets typically between $1.1$ and $1.7$ times those of the refit weighted baseline. Two configurations sit outside the pattern and are worth examining on their own.

On EuroSAT MS with SpectralGPT the classifier has itself collapsed to $0.187$ accuracy, and no conformal procedure recovers information the predictive distribution no longer carries. Split CP and Mondrian-$\rho$ return $0.149$ and $0.181$ with average sets of $0.89$ and $0.91$ labels out of ten, which in a single-label task is attainable only by returning empty sets. The frozen weighted baseline is the only method at the nominal level, at $0.954$, and it reaches it with $8.61$ of the ten labels, a set that excludes almost nothing. Mondrian with the proxy returns $0.854$ with $7.64$ and the refit weighted baseline $0.828$ with $7.55$, so both undercover.

On Pavia University the same backbone shows the opposite behaviour, and the refit is what separates the two cases. The frozen proxy over-covers at $0.997$ with $6.07$ labels out of nine, whereas refitting it on the degraded calibration set returns $0.960$ with $1.79$, against $0.953$ with $1.71$ for the frozen weighted baseline and $0.948$ with $1.60$ for the refit one. Mondrian proxy matches both reweighting benchmarks in efficiency and validity, without reading a single test input.

\smallskip\noindent\textbf{Multi-label classification.}

On the multi-label benchmarks the methods separate less in coverage and almost not at all in width. Over the eight cases of Table~\ref{tab:backbones}, Mondrian with the proxy falls below the nominal level once and the refit proxy twice, against five times for the frozen weighted baseline and every one of the eight for the refit baseline. Mondrian grouping attains that level at no appreciable price in efficiency, with sets between $0.92$ and $1.07$ times those of the refit weighted baseline, so on these two benchmarks it reaches a level the reweighting benchmarks do not and returns sets of the same width. At 10 dB under Gaussian noise on BigEarthNet v2 the proxy variants cost between $1.06$ and $1.09$ the set size of split CP and the absolute sizes are governed by the backbone rather than by the method, ranging from $9.57$ labels with DINOv3 to 17.84 with ResNet-50 out of nineteen. Under the strict criterion~\eqref{eq:multilabel_score} the threshold must accommodate the least well detected label of the most difficult samples, so set sizes follow the tail of the per-sample difficulty distribution.

MLRSNet separates the two approaches more sharply. On three out of the four backbones the proxy variants are the only ones at the nominal level, at $0.950$, $0.962$ and $0.957$ with MobileNetV4-S, DINOv3 and SpectralGPT respectively, while weighted baselines never reach it, staying between $0.932$ and $0.949$, with set size that differ by at most $7\%$. Split CP is below the level on all backbones and Mondrian-$\rho$ on two.

\smallskip\noindent\textbf{Change detection.}

On OSCD the label set has two elements: change, no-change. With ResNet-50 at 10 dB all six methods lie within 0.14 labels of one another. The distinction that matters is not the set size, but whether it is empty, an empty set being the only way in which a binary predictor fails. SpectralGPT is again the least robust backbone here, split CP and Mondrian-$\rho$ attaining $0.828$ and $0.831$ where the three remaining backbones attain $0.944$ and above. The proxy recovers most of this shortfall, to $0.943$ versus $0.958$ for the frozen weighted baseline, with sets of $1.78$ and $1.64$ labels out of two.

\subsection{Operating Limits}
\label{sec:limits}

\begin{figure}[t]
\centering
\includegraphics[width=0.48\textwidth]{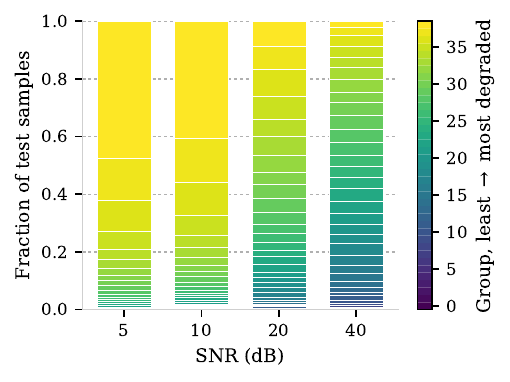}

\caption{Mean occupancy of the isotonic partition against Gaussian corruption for Mondrian-$\rho$
(MLRSNet with ResNet-50). Each column is one SNR severity level and
each band one group, ordered by $\rho$ from least to most degraded.
Test mass migrates towards the upper groups as the SNR ratio falls, which is the behaviour the partition is constructed to exploit.}
\label{fig:occupancy}
\end{figure}

The Mondrian-partitioned methods absorb the covariate shift by redistributing the test samples across their groups. The score $\rho$ uses no labels and orders samples by how far they have been perturbed, the partition groups them by $\rho$ and each group receives its own threshold. Figure~\ref{fig:occupancy} shows it: the test probability mass migrates towards the upper groups, which is the behaviour the partition is built to exploit.
Within a group, \eqref{eq:local_exchange} holds only if the calibration and the test scores in that group follow the same distribution. The samples arriving in the upper groups are more degraded than the clean calibration samples that defined those groups, so the condition no longer holds there and it fails where most of the test batch now concentrates.

\smallskip\noindent\textbf{The clean-calibration ceiling.} The uppermost group occupancy heralds saturation of the Mondrian partition, with no higher threshold left for Mondrian-$\rho$ to assign. Where more than a fraction $\alpha$ of the test samples carry scores above that value, no method calibrated on that set reaches the nominal level, whatever partition it uses, because a partition moves mass between groups without raising the calibration ceiling. In this limit, the whole batch falls into one or just a few groups, making the effective partition closer to a single threshold again and the method degrades into split CP with a threshold taken from the most degraded part of the clean calibration set.

The proxy variants relax that bound rather than removing it. Their calibration set adds proxy-degraded samples, so the upper groups are defined by samples of similar kind as those arriving at test time and \eqref{eq:local_exchange} holds again. The ceiling returns once the severity at test time passes that of the proxy. Table~\ref{tab:validity} shows the effect, with 39\,\% to 62\,\% of configurations valid when no proxy-degraded samples enter the calibration set and 53\,\% to 89\,\% when they do.

\smallskip\noindent\textbf{Label-free indicators.} The score $\rho$ needs no labels, so the occupancy of an incoming batch can be measured directly and a batch gathering in the upper groups is a first warning. A second one, is the empty-set rate,  an empty set cannot hold the true label, so a rate above $\alpha$ proves that the nominal level has been missed. Table~\ref{tab:validity} reports it, with empty sets in 1.0\,\% of cases for Mondrian-$\rho$ and 0.5\,\% for the proxy variants.

%=============================================================================
\section{Conclusion}
\label{sec:conclusions}

The present work proposed a novel set of conformal prediction methods that quantify predictive uncertainty under covariate shift, while requiring strictly less information than weighted conformal prediction at deployment, the standard baseline, with a modest cost in efficiency and under a weaker assumption, namely exchangeability of the nonconformity scores within each group. The proposed mechanism is a label-free grouping score combining the sensitivity of the classifier to its input with the reconstruction error of an autoencoder trained on clean data, used as a Mondrian taxonomy so that each group carries its own conformal threshold.

The proposed Mondrian methods are hierarchically nested, each one a special case of the next. \emph{Mondrian-$\rho$} with $K=1$ collapses to \emph{split CP}, with one group and one threshold. \emph{Mondrian + proxy} is \emph{Mondrian-$\rho$} calibrated on the clean calibration samples together with the proxy samples, rather than on the clean samples alone. \emph{Mondrian + proxy refit} is the same construction re-estimated at each SNR severity level. 
Every step requires strictly more information than the one before it, yet all remain inductive.

The proposed methods are inductive rather than transductive, in that the predictor is fixed at calibration and never measures the incoming batch, so it continues to operate when the conditions around the model may change abruptly and no sample of the shifted distribution is yet available, while weighted conformal prediction is transductive, since its weights are functions of the test inputs. A second advantage is simplicity, both of the formalism and of the implementation. The Mondrian-partitioned methods absorb the covariate shift by redistributing the test samples across the groups, each of which carries its own threshold, rather than by estimating a density ratio, hence non-dependent on a density ratio estimator. This is particularly relevant in remote sensing, where changes in acquisition conditions can affect the statistical properties of incoming imagery and where access to representative samples from the shifted domain may be limited.

Empirical evaluation across Sentinel-2 multispectral, ROSIS hyperspectral and aerial RGB imagery, covering scene classification, multi-label land cover mapping and change detection, using four backbones and four corruption types, demonstrated the effectiveness of the framework across different remote sensing data modalities and prediction tasks.
 
With validity preceding efficiency, the Mondrian proxy variants reach the nominal level in 53\,\% to 89\,\% of configurations depending on the corruption type, against 27\,\% to 41\,\% for the two weighted baselines and in the trade-off between undercoverage and set size they are Pareto-optimal solutions, holding the lowest undercoverage in eight of the ten dataset and SNR
severity combinations, while their coverage is the most stable across the SNR sweep. The cost is a limited loss of set size efficiency. Robustness to degradation proved to be a property of the pairing of backbone and dataset, rather than of the convolutional or transformer-based architecture. Clean performance therefore does not predict behaviour under shift, which strengthens the case for the label-free monitoring proposed. In the context of remote sensing, these findings highlight the importance of assessing predictive reliability under changing image acquisition conditions, rather than relying solely on performance measured on clean imagery. We further identified operating limits, each detectable on incoming acquisitions without labels, so the regime in which the method degrades is recognizable at deployment. Ultimately, these findings contribute to laying the foundation for reliable, safer autonomous optical sensor systems through label-free uncertainty monitoring.

Future work includes controlling how set size grows with severity for graceful degradation, integrating the label-free diagnostics further into operational remote sensing pipelines, exploring its potential role in mission risk assessment, generalizing the grouping to any distribution shift and disentangling the aleatoric and epistemic components within the downstream predictive uncertainty quantified by conformal prediction.

\section*{Acknowledgment}
The authors would like to thank Professor  A. Gammerman for helpful discussions on conformal prediction.

% =============================================================================

\begin{table}[!t]
\centering
\caption{Ablation on grouping score. Mondrian-$\rho$ on EuroSAT MS with
ResNet-50 at 10\,dB, $\alpha=0.05$. The upper block show score-based against random grouping, i.e. Mondrian Random, with group cardinalities held equal. Any improvement of the former over the latter is attributable to $\rho$ rather than to the partition. The lower block analyzes the effect of each component of the grouping score separately.}
\label{tab:grouping_ablation}
\renewcommand{\arraystretch}{1.2}
{\footnotesize
\begin{tabular*}{\columnwidth}{@{\extracolsep{\fill}}lccc@{}}
\toprule
\textbf{Variant} & $K$ & \textbf{Coverage} & \textbf{Set size} \\
\midrule
\multicolumn{4}{l}{\textit{Group assignment, with $\rho$ fixed}} \\
\quad Random, cadinality preserved & 16 & 0.782$\pm$0.018 & 0.89 \\
\quad By $\rho$ (isotonic fit) & 16 & \textbf{0.930}$\pm$0.014 & 1.57 \\
\midrule
\multicolumn{4}{l}{\textit{Components of $\rho$, isotonic refitted to each score}} \\
\quad $\rho=e$ only & 8 & 0.859$\pm$0.094 & 1.76 \\
\quad $\rho=\lVert J\rVert_F^{2}$ only & 22 & 0.804$\pm$0.008 & 1.22 \\
\quad $\rho=e\cdot\lVert J\rVert_F^{2}$ & 16 & \textbf{0.930}$\pm$0.014 & 1.57 \\
\bottomrule
\end{tabular*}
}
\end{table}

\appendices

\begin{table*}[t]
\centering
\caption{Spectrally localized corruption. Gaussian noise applied to a single
Sentinel-2 band at 5\,dB, EuroSAT MS with ResNet-50, $\alpha=0.05$. Coverage
below the nominal level is in bold. Each cell gives the empirical coverage over
50 calibration draws, $\pm$ one standard deviation across draws, with the
average set size in brackets.}
\label{tab:band_ablation}
\renewcommand{\arraystretch}{1.2}
\setlength{\tabcolsep}{3pt}
{\scriptsize
\begin{tabular*}{\textwidth}{@{\extracolsep{\fill}}lcccccc@{}}
\toprule
\textbf{Band} & \textbf{Split CP} & \textbf{Mondrian-$\rho$ (ours)} & \textbf{+ proxy (ours)} & \textbf{+ proxy refit (ours)} & \textbf{WCP (frozen)} & \textbf{WCP (refit)} \\
\midrule
B1 (443\,nm)   & \textbf{0.943$\pm$0.004}~(0.95) & 0.985$\pm$0.002~(1.12) & 0.983$\pm$0.002~(1.12) & 0.984$\pm$0.002~(1.14) & 0.957$\pm$0.008~(0.97) & 0.955$\pm$0.008~(0.96) \\
B2 (490\,nm)   & \textbf{0.902$\pm$0.005}~(0.91) & 0.962$\pm$0.006~(1.21) & 0.963$\pm$0.005~(1.22) & 0.967$\pm$0.004~(1.25) & \textbf{0.945$\pm$0.010}~(0.97) & 0.950$\pm$0.006~(0.98) \\
B3 (560\,nm)   & \textbf{0.939$\pm$0.004}~(0.95) & 0.980$\pm$0.003~(1.12) & 0.979$\pm$0.002~(1.14) & 0.980$\pm$0.002~(1.15) & 0.956$\pm$0.008~(0.97) & 0.955$\pm$0.009~(0.96) \\
B4 (665\,nm)   & \textbf{0.938$\pm$0.004}~(0.95) & 0.983$\pm$0.002~(1.12) & 0.981$\pm$0.002~(1.12) & 0.982$\pm$0.002~(1.14) & 0.956$\pm$0.008~(0.97) & 0.955$\pm$0.005~(0.97) \\
B5 (705\,nm)   & \textbf{0.913$\pm$0.005}~(0.92) & 0.968$\pm$0.006~(1.20) & 0.968$\pm$0.005~(1.19) & 0.971$\pm$0.004~(1.21) & \textbf{0.948$\pm$0.009}~(0.97) & 0.952$\pm$0.005~(0.97) \\
B6 (740\,nm)   & \textbf{0.945$\pm$0.004}~(0.95) & 0.985$\pm$0.002~(1.11) & 0.983$\pm$0.002~(1.12) & 0.984$\pm$0.002~(1.14) & 0.958$\pm$0.008~(0.97) & 0.955$\pm$0.009~(0.96) \\
B7 (783\,nm)   & \textbf{0.943$\pm$0.004}~(0.95) & 0.985$\pm$0.002~(1.12) & 0.983$\pm$0.002~(1.12) & 0.984$\pm$0.002~(1.14) & 0.957$\pm$0.008~(0.97) & 0.955$\pm$0.008~(0.96) \\
B8 (842\,nm)   & \textbf{0.905$\pm$0.005}~(0.92) & 0.961$\pm$0.006~(1.18) & 0.963$\pm$0.005~(1.22) & 0.966$\pm$0.004~(1.23) & \textbf{0.946$\pm$0.009}~(0.97) & 0.950$\pm$0.005~(0.98) \\
B8A (865\,nm)  & \textbf{0.943$\pm$0.003}~(0.95) & 0.985$\pm$0.002~(1.12) & 0.983$\pm$0.002~(1.12) & 0.984$\pm$0.002~(1.15) & 0.957$\pm$0.008~(0.97) & 0.955$\pm$0.007~(0.96) \\
B9 (945\,nm)   & \textbf{0.945$\pm$0.004}~(0.95) & 0.985$\pm$0.002~(1.11) & 0.983$\pm$0.002~(1.12) & 0.984$\pm$0.002~(1.15) & 0.958$\pm$0.008~(0.97) & 0.955$\pm$0.007~(0.96) \\
B10 (1375\,nm) & \textbf{0.944$\pm$0.004}~(0.95) & 0.984$\pm$0.002~(1.11) & 0.983$\pm$0.002~(1.12) & 0.983$\pm$0.002~(1.14) & 0.958$\pm$0.008~(0.97) & 0.955$\pm$0.008~(0.96) \\
B11 (1610\,nm) & \textbf{0.911$\pm$0.005}~(0.92) & 0.968$\pm$0.006~(1.19) & 0.967$\pm$0.005~(1.20) & 0.971$\pm$0.004~(1.21) & \textbf{0.948$\pm$0.009}~(0.97) & 0.952$\pm$0.005~(0.97) \\
B12 (2190\,nm) & \textbf{0.944$\pm$0.004}~(0.95) & 0.985$\pm$0.002~(1.12) & 0.983$\pm$0.002~(1.13) & 0.984$\pm$0.002~(1.14) & 0.957$\pm$0.008~(0.97) & 0.955$\pm$0.008~(0.96) \\
\bottomrule
\end{tabular*}}
\end{table*}

\section{Ablations}
\label{sec:ablations}

All ablations are performed on EuroSAT MS with the ResNet-50 backbone under Gaussian corruption.

\subsection{Components of the Score $\&$ Calibration Partitioning}
\label{subsec:score_ablation}
The first-order argument of Sec.~\ref{subsec:score} asserts that both factors
of $\rho$ are required. Table~\ref{tab:grouping_ablation} evaluates each in
isolation.

\label{subsec:grouping_ablation}
A Mondrian procedure with any partition allows more flexibility than a single global threshold, so part of the improvement over Split conformal might derive from partitioning as such rather than from what $\rho$ measures. Table~\ref{tab:grouping_ablation} isolates this by assigning group membership uniformly at random while preserving the group sizes produced by the isotonic fit. The random partition preserves the number and sizes of the groups and randomizes only which samples fall into each.

\subsection{Sensitivity to the Proxy}
\label{subsec:proxy_ablation}
The proxy variants require the type of corruption to be known and the
question is how exactly it must be known in advance. Table~\ref{tab:proxy_ablation}
reports the coverage of Mondrian with the proxy on EuroSAT MS with ResNet-50
when the proxy is calibrated on the corruption encountered at test time, on
all four types together and on a type other than the one encountered. The
three agree to within one standard deviation at every severity level, and at
5\,dB the mismatched proxy attains 0.955 against 0.933 for the matched one.
The partition therefore responds to the magnitude of the perturbation rather
than to its form, which is what the construction of $\rho$ would lead one to
expect, and the requirement reduces in practice to the presence of some
corruption of comparable magnitude.

\begin{table}[!t]
\centering
\caption{Sensitivity of the proxy to the corruption used to calibrate it.
Coverage of Mondrian + proxy on EuroSAT MS with ResNet-50, averaged over the
four corruption models at each level, $\alpha=0.05$. \emph{Matched} calibrates
the proxy on the same corruption seen at test time, \emph{mixed} on all four
corruption types present in calibration and \emph{mismatched} on a type different than the one seen at test time, e.g. calibrated on Gaussian noise and evaluated on impulse noise.}
\label{tab:proxy_ablation}
\renewcommand{\arraystretch}{1.2}
\setlength{\tabcolsep}{3pt}
{\footnotesize
\begin{tabular*}{\columnwidth}{@{\extracolsep{\fill}}lcccc@{}}
\toprule
\textbf{Proxy} & \textbf{40\,dB} & \textbf{20\,dB} & \textbf{10\,dB} & \textbf{5\,dB} \\
\midrule
Matched & 0.951$\pm$0.005 & 0.972$\pm$0.013 & 0.982$\pm$0.017 & 0.933$\pm$0.028 \\
Mixed & 0.950$\pm$0.005 & 0.970$\pm$0.013 & 0.987$\pm$0.005 & 0.930$\pm$0.040 \\
Mismatched & 0.949$\pm$0.005 & 0.969$\pm$0.014 & 0.987$\pm$0.005 & 0.955$\pm$0.025 \\
\bottomrule
\end{tabular*}
}
\end{table}

\subsection{Spectrally Localized Corruption}
\label{subsec:band_ablation}
Table~\ref{tab:band_ablation} applies the Gaussian corruption to one
Sentinel-2 band at a time, at the most severe level of the sweep. Four bands
account for almost all of the damage, B2, B5, B8 and B11, in which split
conformal falls to $0.90$. In the remaining nine the shortfall stays within one
point of the nominal level.

\subsection{Further Ablations}
\label{subsec:further_ablations}

Additional ablation experiments are provided in the supplementary material, together with every result table in full and the algorithms for weighted conformal prediction and the subsampled Jacobian. The miscoverage $\alpha$ level is varied between $0.01$ and $0.10$, the spatial window between $9\times9$ and $31\times31$ on the two pixel-level datasets. We further evaluate the convergence of coverage as the number of calibration draws increases and compare the subsampled Jacobian approximation against its exact counterpart.

% =============================================================================

\bibliographystyle{IEEEtran}
\bibliography{refs_final}

\end{document}